\documentclass{article}
\usepackage[OT1]{fontenc}
\usepackage{spconf,amsmath,amssymb,amsfonts,graphicx,hyperref}
\usepackage{cite}
\usepackage{booktabs}
\usepackage{textcomp}
\usepackage{xcolor}
\usepackage{amsthm}
\usepackage{enumitem}
\graphicspath{{./}{output/}}

\newtheorem{assumption}{Assumption}
\newtheorem{theorem}{Theorem}

\newtheorem{lemma}{Lemma}
\title{FEDIDEALS: FEDERATED INFERRED-DOMAIN EXPERT ROUTING WITH BRANCH-SPECIFIC ADAPTIVE LAYER-WISE SCALING}
\name{Yiyun Luo$^{*}$, Xiaoyu Ren$^{*}$, Zeshen Li, Howard H. Yang$^{\dagger}$
\thanks{$^{*}$Yiyun Luo and Xiaoyu Ren contributed equally to this work and share first authorship.
$^{\dagger}$Corresponding author: Howard H. Yang.}}
\address{ZJU-UIUC Institute, Zhejiang University, Haining 314400, China}

\begin{document}
\maketitle
\begin{abstract}
Data heterogeneity is a well-known challenge in federated learning, producing
client drift.
Clustered mixture-of-experts (MoE) separates coarse-grained
inter-domain variation, yet it still applies a uniform step size to every
client and layer, overlooking layer-wise reliability differences.
Therefore, we propose FedIDEALS (Federated Inferred-Domain Expert Routing
with Adaptive Layer-Wise Scaling), which keeps an independent per-cluster,
per-branch controller combining a cluster-level reliability factor with a
client-specific conflict factor to rescale per-layer learning rates.
Our
analysis isolates scaled client-drift terms in a conditional convergence
bound, which can be tightened without additional communication rounds.
Experiments on four image benchmarks show that FedIDEALS
consistently improves accuracy and generally reduces across-seed variation relative to the federated MoE baseline
under label-distribution skew and client-level label-noise heterogeneity.
Overall, our work provides theoretical and empirical evidence that
branch-specific, layer-wise adaptation is inherently well-suited to
intra-cluster heterogeneity.
\end{abstract}

\section{Introduction}

\label{sec:introduction}

Federated learning (FL) enables distributed clients to collaboratively train a
model without transferring their private data to a central server~\cite{fedavg,kairouz}.
In practice, however, clients often differ substantially in their
label distributions~\cite{fedprox}, annotation quality~\cite{fednoro}, and
feature statistics~\cite{fedbn}, leading to data heterogeneity.
Local objectives then favor different optimization directions, producing client
drift and weakening the reliability of model aggregation~\cite{scaffold}.
Although existing drift-correction methods~\cite{feddyn,feddc} can
stabilize the optimization of a global model, a one-model-fits-all
solution may remain unsuitable when the client population contains several
distinct latent domains~\cite{pfedme}.

Clustered FL and federated mixture-of-experts (MoE) address this structural
heterogeneity by grouping related clients and assigning a specialized model to
each group~\mbox{\cite{cfl,ifca,fedmix}}, or by learning a client-specific
weighting over a shared set of component models~\cite{fedem}.
A representative framework, FLEXIBLE~\cite{flexible}, infers the number of
latent client domains from the similarity among client updates and trains an
expert together with a privacy-preserving gating proxy~\cite{dpsgd} for each
inferred cluster.

This architecture separates coarse-grained inter-domain variation, but the
inferred clusters are not necessarily homogeneous: clients within a cluster may
still issue conflicting updates, and the reliability of these updates varies
across parameter layers~\cite{fedadam}. These two effects are not expressible by a single step size, since it can either over-weight conflicting updates or under-use the reliable ones.
Applying one step size to every client and layer, and one adaptation strategy to
branches, leaves this residual disagreement unaddressed, which impairs
expert specialization and the routing decisions.

As illustrated in Figure~\ref{fig:fedideals-framework}, FedIDEALS closes this
gap by giving every inferred domain and branch its own lightweight controller.
Inspired by the layer-wise adaptive optimization principle of Fed-LAMB~\cite{fedlamb}
and the per-parameter adaptivity of Adam~\cite{adam}, the controller combines a
domain-level reliability factor with a client-specific conflict factor measuring
disagreement with the domain consensus, and uses their smoothed product to
rescale per-layer learning rates in the next round.
Because the expert and gating branches keep independent statistics, each adapts
to its own update geometry, so that inferred-domain routing handles inter-domain
structure while adaptive scaling handles the residual disagreement within each
domain.
The controller reuses the updates already exchanged during federated training
and therefore introduces no additional communication round.

The contributions of this work are summarized as follows:
\begin{itemize}[itemsep=2pt, topsep=2pt, parsep=0pt, partopsep=0pt]
    \item We propose FedIDEALS, which couples inferred-domain expert routing with branch-specific, layer-wise adaptive scaling through independent expert and gating controllers that add no communication round.

    \item We provide a convergence analysis in which the adaptive scales replace the client-drift terms with effective heterogeneity terms, tightening the expected optimality gap without extra communication.

    \item We evaluate FedIDEALS on four benchmarks under label-distribution skew and client-level label noise, where it consistently improves accuracy over federated MoE baseline with lower across-seed variation.
\end{itemize}
\section{System Model and Methodology}
\label{sec:methodology}
We consider an edge learning system comprises one edge server and $N$ clients.
The edge server coordinates with the clients to learn a parameter that minimizes the following global loss function:
\begin{equation}
    \ell(w)=\frac{1}{N}\sum_{n=1}^{N}\ell_n(w),
    \label{eq:global-objective}
\end{equation}
where $\ell_n(w)$ denotes the loss function constructed based on client $n$'s local dataset.

\begin{figure}[!t]
    \centering
    \includegraphics[width=\columnwidth]{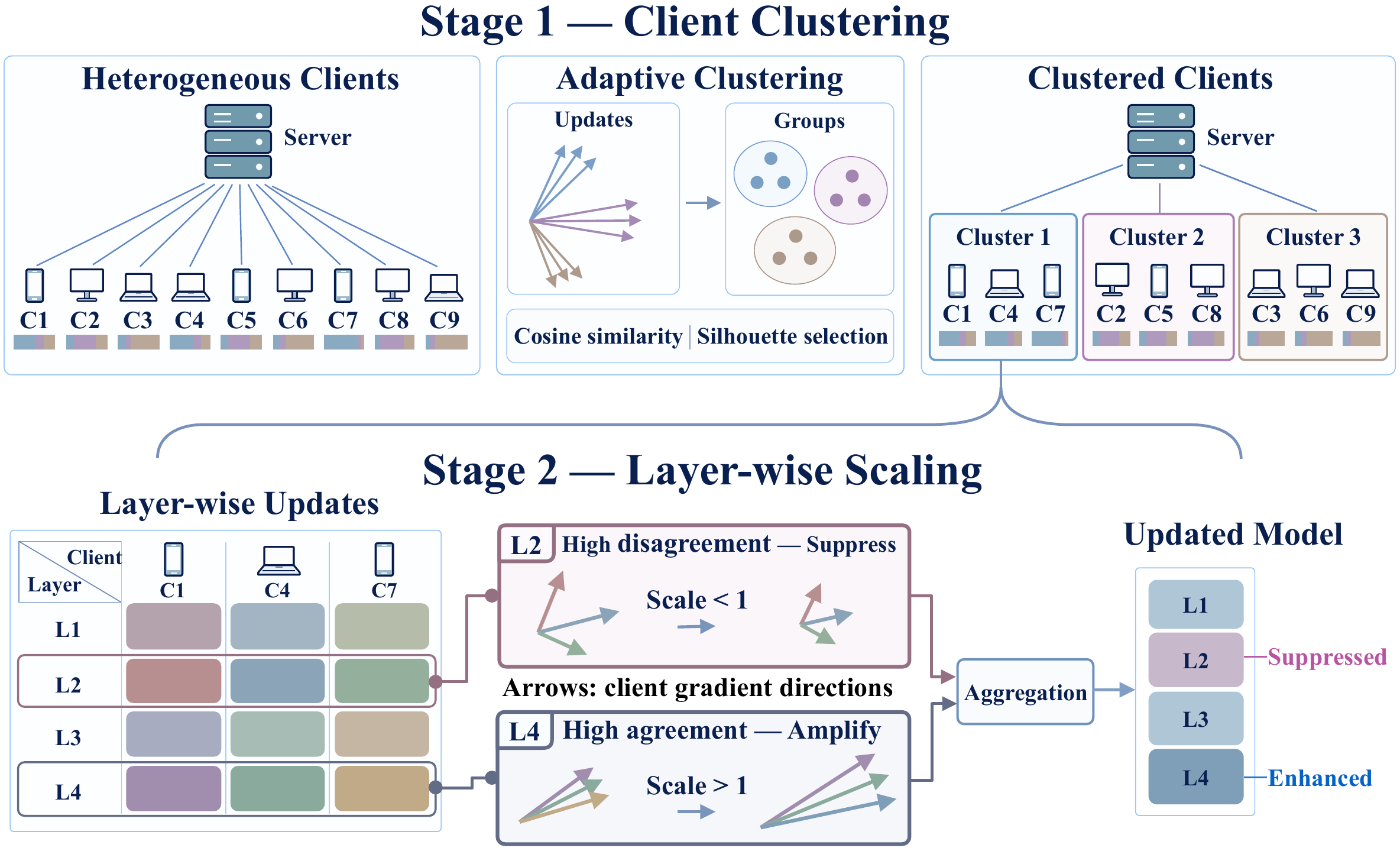}
    \caption{An overview of FedIDEALS.}
    \label{fig:fedideals-framework}
\end{figure}

To preserve clients' data privacy, the model learning is carried out in the FL manner, which enhances privacy but may give rise to the issue of data heterogeneity.
In response, we propose FedIDEALS, which alleviates this defect by 
($i$) grouping the clients in $K$ clusters, where clients within the same cluster have higher similarity in their data distribution, 
($ii$) assigning a specific model, termed expert, for each cluster, which can be trained to better fit the data distribution in each group, 
and ($iii$) employing a gating network that connects the experts trained in different clusters.
The general procedure of FedIDEALS is depicted in Figure~\ref{fig:fedideals-framework}, and the designs are detailed below.


\subsection{Domain Clustering and Training}
FedIDEALS groups the clients into clusters using their locally trained parameters \cite{flexible}.
Specifically, the clients first perform a few model training rounds via standard FL methods (e.g., FedAvg).
Then, the server groups clients by cosine similarity between changes of their local parameters relative to the globally shared initial model.
The (optimal) number of clusters is determined using the silhouette score~\cite{silhouette}, which favors intra-cluster similarity and inter-cluster separation in the dataset distribution.
Once client clustering is complete, it remains unchanged during subsequent training.


Each cluster maintains a cluster-specific model, referred to as an expert, trained by all the clients within that cluster.
Each gate is an autoencoder trained with mean squared reconstruction
loss. Top-1 routing selects the expert whose gate best reconstructs
the input.

Let $K$ be the number of clusters inferred by the server, and let
$\Lambda_k$ denote the set of clients in cluster $k$ for
$k=1,\ldots,K$. The cluster-averaged expert and gating losses are
\begin{equation}
    \bar f_k(w)=\frac{1}{N_k} \!\! \sum_{n\in\Lambda_k}f_n(w) ~~
    \text{and} ~~
    \bar g_k(v)=\frac{1}{N_k} \!\!\sum_{n\in\Lambda_k}g_n(v)
    \label{eq:cluster-objectives}
\end{equation}
where $N_k=|\Lambda_k|$, and $f_n(w)$ and $g_n(v)$ denote client $n$'s local expert loss and gating loss, respectively.
Combining $\bar f_k$ and $\bar g_k$ across clusters, we define
\begin{equation}
    L(w,v)
    =\sum_{k=1}^{K}\frac{N_k}{N}
    \bar f_k(w_k)\,\bar g_k(v_k),
    \label{eq:overall-training-objective}
\end{equation}
where $w_k$ and $v_k$ are the parameters of the expert and gating
networks in cluster $k$, respectively. We collect these parameters
across clusters as $w=(w_1,\ldots,w_K)$ and $v=(v_1,\ldots,v_K)$
and use $L(w,v)$ as a surrogate for the global objective in
\eqref{eq:global-objective}.


In each cluster, the clients train their expert and gating loss functions via stochastic gradient descent. 
In round $t$, clients in cluster $k$ initialize their expert
and gating proxy with the corresponding cluster-level
parameters $\bar w_k^t$ and $\bar v_k^t$,
and perform local updates:
\begin{align}
w_n^{t,r+1}
&=w_n^{t,r}-\eta_f\nabla f_n(w_n^{t,r}),
\label{eq:unscaled-local-update}\\
v_n^{t,r+1}
&=v_n^{t,r}-\eta_g\nabla g_n(v_n^{t,r}),
\label{eq:unscaled-gating-update}
\end{align}
where $r$ counts the local steps and $\eta_f,\eta_g$ are
learning rates.

By grouping clients with similar data distributions and training
a specialized expert for each cluster, this MoE framework
mitigates data heterogeneity by reducing update conflicts across
domains. However, intra-cluster heterogeneity may still cause conflicting updates, motivating the adaptive local learning rates introduced in the following subsection.

\subsection{Data-Heterogeneity-Aware Scaling Factor}

FedIDEALS scales local learning rates according to layer reliability
and client agreement~\cite{fedlamb}. We apply scaling to both expert and gating training.
Below, we describe the expert branch; the gating branch follows
the same procedure.

For layer-wise scaling, we introduce the subscript $\ell$
to index parameter layers and compute the cluster-average
parameter change as
$\Delta_{k,\ell}^{t}
=\frac{1}{N_k}\sum_{n\in\Lambda_k}\Delta_{n,k,\ell}^{t}$, 
where $\Delta_{n,k,\ell}^{t}$ is the difference between
client $n$'s post-training parameters and the received model
parameters at layer $\ell$ in round $t$.

\noindent\textbf{Layer reliability: }
We define the log-SNR of layer $\ell$ in cluster $k$ as follows:
\begin{equation}
V_{k,\ell}^{t}
=\log\left(
\frac{\|\Delta_{k,\ell}^{t}\|_2^2+\epsilon}
{\sum_{n\in\Lambda_k}
\|\Delta_{n,k,\ell}^{t}-\Delta_{k,\ell}^{t}\|_2^2+\epsilon}
\right),
\label{eq:layerwise-snr}
\end{equation}
where $\epsilon>0$ ensures numerical stability.
We compute the raw reliability factor as
$\widehat{\rho}_{k,\ell}^{\,t}
=\operatorname{Clip}_{[m,M]}
\left(1+\kappa\operatorname{zscore}(V_{k,\ell}^{t})\right)$,
where $\operatorname{zscore}$ applies z-score standardization
across layers.
Here, $\kappa\geq0$ controls the scaling strength, and clipping
bounds the factor between $m$ and $M$.
Layers with higher relative SNR receive larger factors.

\noindent\textbf{Directional agreement: }
Let $d_{n,k,\ell}^{\,t}$ denote the cosine similarity between
$\Delta_{n,k,\ell}^{t}$ and the cluster reference
$\Delta_{k,\ell}^{t}$. The raw conflict factor is
\begin{equation}
\widehat{c}_{n,k,\ell}^{\,t}
=\exp\!\left[-\lambda
\max\!\left(0,-d_{n,k,\ell}^{\,t}\right)\right],
\label{eq:conflict-factor}
\end{equation}
where $\lambda\geq0$ controls suppression.
The factor equals $1$ for nonnegative similarity and decreases
when the client's direction opposes the cluster reference.

The smoothed factors $\rho_{k,\ell}^{t}$ and $c_{n,k,\ell}^{t}$
start at $1$ and are updated by taking a weighted average
of their previous values and the current raw estimates.
Their product $s_{n,k,\ell}^{t}=\rho_{k,\ell}^{t}c_{n,k,\ell}^{t}$
is the scaling factor applied to the learning rate $\eta_f$
at layer $\ell$ in round $t+1$.


\section{Theoretical Analysis}
\label{sec:theory}

We derive FedIDEALS' convergence rate to quantify its training efficiency.
We begin by listing our assumptions below.

\begin{assumption}
\label{ass:smoothness}
For every client $n$, the expert and gating losses have
Lipschitz-continuous gradients:
$\|\nabla f_n(w)-\nabla f_n(w')\|_2
\leq L_f\|w-w'\|_2$ and
$\|\nabla g_n(v)-\nabla g_n(v')\|_2
\leq L_g\|v-v'\|_2$
for all parameter pairs, where $L_f,L_g>0$ are common
bounds over all clients.
\end{assumption}

\begin{assumption}
\label{ass:layerwise-heterogeneity}
For every round $t$, cluster $\Lambda_k$, client
$n\in\Lambda_k$, and parameter layer $\ell$, there exist
constants $\delta_{f,k,\ell}$ and $\delta_{g,k,\ell}$ such that for all $w$ and $v$,
\begin{equation}
\begin{gathered}
\mathbb{E}_t\!\left[
\left\|\nabla_\ell f_n(w)-\nabla_\ell\bar f_k(w)\right\|_2^2
\right]
\le \delta_{f,k,\ell}^{\,2},\\
\mathbb{E}_t\!\left[
\left\|\nabla_\ell g_n(v)-\nabla_\ell\bar g_k(v)\right\|_2^2
\right]
\le \delta_{g,k,\ell}^{\,2}
\end{gathered}
\end{equation}
where $\mathbb{E}_t[\cdot]$ conditions on the history
before round $t$.
\end{assumption}

\begin{assumption}
\label{ass:pl}
For each cluster $k$, the cluster-averaged losses satisfy
\begin{equation}
\label{eq:pl}
\begin{aligned}
\|\nabla \bar f_k(w)\|_2^2
&\geq 2\mu_f\bigl(\bar f_k(w)-\bar f_k^\star\bigr),\\[4pt]
\|\nabla \bar g_k(v)\|_2^2
&\geq 2\mu_g\bigl(\bar g_k(v)-\bar g_k^\star\bigr)
\end{aligned}
\end{equation}
for all $w$ and $v$, where $\mu_f,\mu_g>0$ are
common constants across clusters.
Here, $\bar f_k^\star=\inf_w \bar f_k(w)$ and
$\bar g_k^\star=\inf_v \bar g_k(v)$.
\end{assumption}

\begin{assumption}
\label{ass:domain-separation}
After clustering, the optimal reconstruction losses satisfy
$|\bar g_j^\star-\bar g_k^\star|\geq\Delta_k$
for every $j\neq k$, where $\Delta_k>0$.
During training, the expert losses satisfy
$\bar f_k(\bar w_k^t)\leq\gamma$
for all clusters and rounds, with $\gamma>0$.
\end{assumption}

Under Assumption~\ref{ass:layerwise-heterogeneity},
summing over layers gives the unscaled heterogeneity bounds
$\sigma_{f,k}^2:=\sum_\ell\delta_{f,k,\ell}^2$
and
$\sigma_{g,k}^2:=\sum_\ell\delta_{g,k,\ell}^2$.
To account for layer-wise scaling, we define the
round-dependent weighted heterogeneity as
\begin{equation}
\begin{aligned}
\widetilde{\sigma}_{f,k,t}^{\,2}
&:=\frac{1}{N_k}\sum_{n\in\Lambda_k}\sum_\ell
\left(s_{n,k,\ell}^{f,t}\right)^2
\delta_{f,k,\ell}^2,\\
\widetilde{\sigma}_{g,k,t}^{\,2}
&:=\frac{1}{N_k}\sum_{n\in\Lambda_k}\sum_\ell
\left(s_{n,k,\ell}^{g,t}\right)^2
\delta_{g,k,\ell}^2,
\end{aligned}
\label{eq:effective-heterogeneity}
\end{equation}
where each sum over $\ell$ runs over all layers
of the branch.

The scales in \eqref{eq:effective-heterogeneity} are computed from the
previous round's parameter changes and held fixed throughout the local steps
of round $t$. Let $P_f$ and $P_g$ denote the numbers of expert and gating
layers, with $d_{f,\ell}$ and $d_{g,\ell}$ parameters in their respective
$\ell$th layers. The corresponding block-diagonal scaling matrices are
\begin{equation}
\begin{aligned}
\Gamma_{n,k}^{f,t}
&=\operatorname{diag}\!\bigl(
s_{n,k,1}^{f,t}I_{d_{f,1}},\ldots,
s_{n,k,P_f}^{f,t}I_{d_{f,P_f}}
\bigr),\\
\Gamma_{n,k}^{g,t}
&=\operatorname{diag}\!\bigl(
s_{n,k,1}^{g,t}I_{d_{g,1}},\ldots,
s_{n,k,P_g}^{g,t}I_{d_{g,P_g}}
\bigr).
\end{aligned}
\end{equation}
At local step $r$, client $n\in\Lambda_k$ applies these matrices to its
expert and gating gradients as follows.
\begin{equation}
\begin{aligned}
w_n^{t,r+1}
&=w_n^{t,r}-\eta_f\Gamma_{n,k}^{f,t}
\nabla f_n(w_n^{t,r}),
\quad w_n^{t,0}=\bar w_k^t,\\
v_n^{t,r+1}
&=v_n^{t,r}-\eta_g\Gamma_{n,k}^{g,t}
\nabla g_n(v_n^{t,r}),
\quad v_n^{t,0}=\bar v_k^t.
\end{aligned}
\label{eq:local-updates}
\end{equation}

To bound the heterogeneity of these scaled updates, define the unscaled
gradient deviations by
\begin{equation}
\begin{aligned}
\zeta^n_{f,k}(w)&=\nabla f_n(w)-\nabla\bar f_k(w),\\
\zeta^n_{g,k}(v)&=\nabla g_n(v)-\nabla\bar g_k(v).
\end{aligned}
\label{eq:deviation}
\end{equation}
By Assumption~\ref{ass:layerwise-heterogeneity} and layer orthogonality,
$\mathbb{E}_t[\lVert\zeta^n_{f,k}(w)\rVert^2]\le\sigma^2_{f,k}$ and
$\mathbb{E}_t[\lVert\zeta^n_{g,k}(v)\rVert^2]\le\sigma^2_{g,k}$. Because the scales are fixed conditional on the history before round $t$, summing Assumption~\ref{ass:layerwise-heterogeneity} over layers and averaging over
clients gives the round-dependent scale-weighted bound
\begin{align}
&\mathbb{E}_t\Big[
  \frac{1}{N_k}\sum_{n\in\Lambda_k}
  \lVert\Gamma^{f,t}_{n,k}\,\zeta^n_{f,k}(w)\rVert^2
\Big] \notag\\
&\quad=\frac{1}{N_k}\sum_{n\in\Lambda_k}\sum_\ell
  \big(s^{f,t}_{n,k,\ell}\big)^2
  \,\mathbb{E}_t\big[
    \lVert\nabla_\ell f_n(w)-\nabla_\ell\bar f_k(w)\rVert^2
  \big] \notag\\
&\quad\le\frac{1}{N_k}\sum_{n\in\Lambda_k}\sum_\ell
  \big(s^{f,t}_{n,k,\ell}\big)^2\delta^2_{f,k,\ell}
  =\tilde\sigma^2_{f,k,t},
  \label{eq:block-orth}
\end{align}
The same argument gives the gating bound with $\tilde\sigma^2_{g,k,t}$.
For an analysis starting at round $t_0\geq0$, choose
deterministic bounds $\widetilde{\sigma}_{f,k}^{\,2}$ and
$\widetilde{\sigma}_{g,k}^{\,2}$ such that
$\widetilde{\sigma}_{f,k,t}^{\,2}
\leq\widetilde{\sigma}_{f,k}^{\,2}$ and
$\widetilde{\sigma}_{g,k,t}^{\,2}
\leq\widetilde{\sigma}_{g,k}^{\,2}$
for all t; bounded scales ensure their existence.

Let $R_f, R_g$ count local expert and gating steps per round,
respectively. 
For privacy, the server adds Gaussian noise
$\xi\sim\mathcal{N}(0,\sigma^2\kappa_{\mathrm{DP}}^2 I_{d_g})$
after aggregating clipped gating updates. Here, $d_g$ is the gating
parameter dimension, $I_{d_g}$ the $d_g\times d_g$ identity matrix,
$\sigma$ the noise multiplier, and $\kappa_{\mathrm{DP}}$ the clipping threshold.

\begin{lemma}[Expert branch]\label{lem:expert}
Under Assumptions~1--3, suppose $\eta_f<1/L_f$ and $R_f\le1/(6\eta_f L_f)$. Then
\begin{equation}
\begin{aligned}
E[\bar f_k(\bar w^t_k)]-\bar f^{\star}_k
&\le[1-R_f\mu_f\eta_f]^t\big(\bar f_k(\bar w^0_k)-\bar f^{\star}_k\big)\\
&\quad+\frac{9\eta_f R_f L_f^2}{2\mu_f^2}\,\tilde\sigma^2_{f,k}.
\end{aligned}
\label{eq:expert-bound}
\end{equation}
\end{lemma}

\begin{lemma}[Gating branch]\label{lem:gating}
Under Assumptions~1--3, suppose $\eta_g<1/L_g$ and $R_g\le1/(6\eta_g L_g)$. Then
\begin{equation}
\begin{aligned}
E[\bar g_k(\bar v^t_k)]-\bar g^{\star}_k
&\le[1-R_g\mu_g\eta_g]^t\big(\bar g_k(\bar v^0_k)-\bar g^{\star}_k\big)\\
&\quad+\frac{9\eta_g R_g L_g^2}{2\mu_g^2}\,\tilde\sigma^2_{g,k}+\frac{L_g\eta_g d_g\sigma^2\kappa_{\mathrm{DP}}^2}{2R_g\mu_g}.
\end{aligned}
\label{eq:gating-bound}
\end{equation}
\end{lemma}

The proofs of Lemmas~\ref{lem:expert} and~\ref{lem:gating} appear in
Appendices~\ref{app:expert} and~\ref{app:gating}, respectively.
Combining the two branch bounds gives the following result for the global objective.

\begin{theorem}
\label{thm:fedideals-convergence}
Let $\eta_f<\frac{1}{L_f}$,
$\eta_g<\frac{1}{L_g}$,
$R_f\leq\frac{1}{6\eta_f L_f}$, and
$R_g\leq\frac{1}{6\eta_g L_g}$.
Then, the loss $L(w^t,v^t)$ and its optimal value
$L^\star$ satisfy
\begingroup
\small
\setlength{\abovedisplayskip}{3pt}
\setlength{\abovedisplayshortskip}{0pt}
\begin{flalign}
&\hspace{1em}\mathbb{E}\!\left[L(w^t,v^t)\right]-L^\star
 \le \sum_{k=1}^{K}\frac{N_k}{N}\Biggl\{
 \frac{\gamma L_g\eta_g d_g\sigma^2\kappa_{\mathrm{DP}}}
      {2R_g\mu_g}
 &&\notag\\[-2pt]
& \hspace{1em}+\bar g_k^\star\bigl[(1-R_f\mu_f\eta_f)^t
 \bigl(f_k(\bar w_k^0)-\bar f_k^\star\bigr)
 +\tfrac{9\eta_f R_f L_f^2}{2\mu_f^2}
  \widetilde{\sigma}_{f,k}^{\,2}\bigr]
 &&\notag\\[-2pt]
&\hspace{1em}+\gamma\bigl[(1-R_g\mu_g\eta_g)^t
 \bigl(\bar g_k(\bar v_k^0)-\bar g_k^\star\bigr)
 +\tfrac{9\eta_g R_g L_g^2}{2\mu_g^2}
  \widetilde{\sigma}_{g,k}^{\,2}\bigr]
 \Biggr\}.
 &&\label{eq:fedideals-convergence}
\end{flalign}
\endgroup

\end{theorem}

\begin{proof}
We reduce the product objective \eqref{eq:overall-training-objective} to the two branch gaps. For each
cluster $k$, write $\bar f_k$ and $\bar g_k$ for the losses at the round-$t$
cluster parameters. The identity
\begin{equation}
\bar f_k\,\bar g_k-\bar f^{\star}_k\,\bar g^{\star}_k
=\bar g^{\star}_k\big(\bar f_k-\bar f^{\star}_k\big)
+\bar f_k\big(\bar g_k-\bar g^{\star}_k\big)
\label{eq:product-identity}
\end{equation}
holds exactly. Since $\bar g_k-\bar g^{\star}_k\ge0$ and, by Assumption~\ref{ass:domain-separation},
$\bar f_k\le\gamma$, we have
\begin{equation}
\bar f_k\,\bar g_k-\bar f^{\star}_k\,\bar g^{\star}_k
\le\bar g^{\star}_k\big(\bar f_k-\bar f^{\star}_k\big)
+\gamma\big(\bar g_k-\bar g^{\star}_k\big).
\label{eq:product-bound}
\end{equation}
Averaging with weights $N_k/N$ and taking expectations,
\begin{equation}
\begin{aligned}
\mathbb{E}[L(w^t,v^t)]-L^{\star}
&\le\sum_{k=1}^{K}\frac{N_k}{N}\Big[\bar g^{\star}_k\big(\mathbb{E}[\bar f_k(\bar w^t_k)]-\bar f^{\star}_k\big)\\
&\qquad+\gamma\big(\mathbb{E}[\bar g_k(\bar v^t_k)]-\bar g^{\star}_k\big)\Big].
\end{aligned}
\label{eq:decomposed}
\end{equation}
The expert and gating gaps in \eqref{eq:decomposed} are bounded separately
in Lemmas~\ref{lem:expert} and~\ref{lem:gating}, respectively.
The expert gap is weighted by $\bar g_k^\star$, while the gating gap,
including the contribution of server noise, is weighted by $\gamma$.
\end{proof}

To interpret the heterogeneity terms in \eqref{eq:fedideals-convergence},
compare \eqref{eq:effective-heterogeneity} with its unscaled counterpart.
For the expert branch, each layer contributes its heterogeneity bound
$\delta_{f,k,\ell}^2$ multiplied by the client average of
$(s^{f,t}_{n,k,\ell})^2$. The weighted sum decreases when the reduction
on suppressed layers outweighs the increase on amplified layers. The
same comparison applies to the gating branch. Unit scales recover the
unscaled heterogeneity terms of FLEXIBLE~\cite{flexible}. A comparison
of the full convergence bounds must also account for the effect of the
scale range on the admissible step sizes and contraction rates.

\section{Experiments}
\label{sec:experiments}

\subsection{Experiment Settings}
\label{sec:experiment-settings}

We evaluate FedIDEALS on CIFAR-100, CIFAR-10N, CIFAR-100N~\cite{cifarn},
and Tiny-ImageNet. Following the use of group-specific data distributions
in clustered FL~\cite{cfl}, we construct four latent client domains per
benchmark, each with a distinct set of classes and a domain-specific color
transformation, such as an additive RGB offset. The main setting uses
20 fully participating clients. We study label-distribution skew and
label-noise skew~\cite{survey}. For label-distribution skew on CIFAR-100
and CIFAR-10N, we distribute the examples of each class among clients
within its domain using a symmetric Dirichlet distribution with
$\alpha\in\{1.0,0.5,0.1\}$~\cite{dirichlet}. For label-noise skew, we
fix $\alpha=1.0$ and assign noisy annotations to 30\% of the clients.
We use the \textit{worse} annotations for CIFAR-10N and the noisy fine
labels for CIFAR-100N~\cite{cifarn}, with noise rates of 40.21\% and
40.20\%, respectively. On Tiny-ImageNet, we randomly reassign 40\% of
each noisy client's labels to classes within its domain. Test labels
remain clean throughout. In the partial-participation setting, 20 of
100 clients are sampled per training round.

Training begins with five FedAvg warm-up rounds. The server selects the
cluster count $K$ by maximizing the silhouette score under cosine
distance. The candidate range is 2--10 on CIFAR-100 and 2--4 on
CIFAR-10N, and both yield four clusters in the recorded runs. We use
ResNet-10 on CIFAR-10N and ResNet-18med on the other benchmarks, with
one scaling coefficient per trainable parameter tensor. Following
FLEXIBLE~\cite{flexible}, we use
95 post-clustering rounds with two local epochs per branch in each round. Clients use SGD with momentum
0.9 and weight decay $10^{-4}$. The initial expert learning rate is
0.04, and the client and server gate learning rates are both 0.01.
The batch size is 10 for CIFAR-100 and Tiny-ImageNet and 40 for
CIFAR-10N and CIFAR-100N. Gating updates are clipped at 1 before
aggregation, with Gaussian noise of standard deviation 0.1 added to
the aggregate. FedIDEALS uses an exponential smoothing coefficient of
0.2 and reliability bounds $[m,M]=[0.2,2.0]$. The default
$(\kappa,\lambda)$ is $(0.6,2.0)$ on CIFAR-100 and $(0.1,3.0)$
otherwise. We compare against FLEXIBLE and four
federated baselines using their published
hyperparameters~\cite{fedavg,fedspeed,fedsmoo,fedlesam,flexible}.
Best accuracy denotes the highest global test accuracy observed across
training rounds. The main full-participation comparisons report best
accuracy as mean $\pm$ standard deviation over four seeds, while the
original sensitivity and ablation studies use one CIFAR-100 run at
$\alpha=1.0$ per configuration.

\subsection{Experiment Results}
\label{sec:experiment-results}

\subsubsection{Robustness to Label Skew and Noise}

Table~\ref{tab:dirichlet-comparison} compares the methods under progressively
stronger Dirichlet heterogeneity.
FedIDEALS improves FLEXIBLE on both datasets at every $\alpha$, and the gain
stays at a comparable level as the skew becomes stronger.
It also attains a smaller across-seed standard deviation than FLEXIBLE in all
six cells.

\begin{table}[!ht]
    \centering
    \caption{Best test accuracy (\%) under Dirichlet heterogeneity.}
    \label{tab:dirichlet-comparison}
    \setlength{\tabcolsep}{3.5pt}
    \resizebox{\columnwidth}{!}{%
    \begin{tabular}{lccc}
        \toprule
        \textbf{CIFAR-100} & $\alpha=1.0$ & $\alpha=0.5$ & $\alpha=0.1$ \\
        \midrule
        FedAvg
            & $35.77\pm0.39$ & $34.70\pm1.44$ & $30.17\pm0.88$ \\
        FedSpeed
            & $39.79\pm1.35$ & $39.67\pm0.59$ & $33.97\pm1.48$ \\
        FedSMOO
            & $33.81\pm0.62$ & $33.30\pm1.04$ & $29.20\pm1.85$ \\
        FedLESAM-D
            & $30.97\pm1.29$ & $28.84\pm1.18$ & $22.46\pm1.74$ \\
        FLEXIBLE
            & $47.13\pm1.41$ & $46.14\pm2.26$ & $42.47\pm1.06$ \\
        FedIDEALS
            & $\mathbf{49.58\pm0.66}$
            & $\mathbf{48.52\pm1.15}$
            & $\mathbf{44.90\pm0.67}$ \\
        \midrule
        \textbf{CIFAR-10N} & $\alpha=1.0$ & $\alpha=0.5$ & $\alpha=0.1$ \\
        \midrule
        FedAvg
            & $54.46\pm1.92$ & $51.46\pm4.07$ & $42.13\pm6.53$ \\
        FedSpeed
            & $63.20\pm1.70$ & $60.25\pm2.79$ & $45.26\pm6.31$ \\
        FedSMOO
            & $55.52\pm3.81$ & $47.79\pm4.20$ & $24.54\pm5.60$ \\
        FedLESAM-D
            & $62.41\pm1.06$ & $54.82\pm3.03$ & $26.46\pm6.17$ \\
        FLEXIBLE
            & $74.06\pm0.88$ & $69.65\pm1.78$ & $53.58\pm3.97$ \\
        FedIDEALS
            & $\mathbf{75.60\pm0.59}$ & $\mathbf{72.06\pm1.65}$ & $\mathbf{55.20\pm3.31}$ \\
        \bottomrule
    \end{tabular}}
\end{table}

Table~\ref{tab:label-heterogeneity} evaluates whether FedIDEALS remains
effective when a subset of clients is trained with incorrect labels: it
improves FLEXIBLE on CIFAR-10N, CIFAR-100N and Tiny-ImageNet, covering both
human annotations and synthetically corrupted labels.
Its lower block ($^*$) scales the system from 20 to 100 clients over the same
four latent domains, keeping the 30\% noisy-client ratio unchanged, and
FedIDEALS remains ahead on all three datasets at this scale.

\begin{table}[!ht]
\centering
\caption{Best test accuracy (\%) under client-level label
heterogeneity ($\alpha=1.0$). $^{*}$ denotes partial participation during stage 2.}
\label{tab:label-heterogeneity}
\setlength{\tabcolsep}{4pt}
\resizebox{\linewidth}{!}{%
\begin{tabular}{lccc}
\toprule
Method & CIFAR-10N & CIFAR-100N & Tiny-ImageNet \\
\midrule
FLEXIBLE
& $74.06\pm0.88$ & $46.25\pm0.44$ & $34.71\pm0.32$ \\
FedIDEALS
& $\mathbf{75.60\pm0.59}$
& $\mathbf{47.88\pm0.33}$
& $\mathbf{36.52\pm0.51}$ \\
\midrule
FLEXIBLE$^*$
& $73.63\pm0.47$ & $41.27\pm0.36$ & $26.91\pm0.38$ \\
FedIDEALS$^*$
& $\mathbf{75.97\pm0.54}$
& $\mathbf{42.16\pm0.40}$
& $\mathbf{28.21\pm0.82}$ \\
\bottomrule
\end{tabular}%
}%

\vskip 2pt

\end{table}

\subsubsection{Hyperparameter Sensitivity and Ablation Study}

\begin{figure}[!ht]
    \centering
    \includegraphics[width=\linewidth]{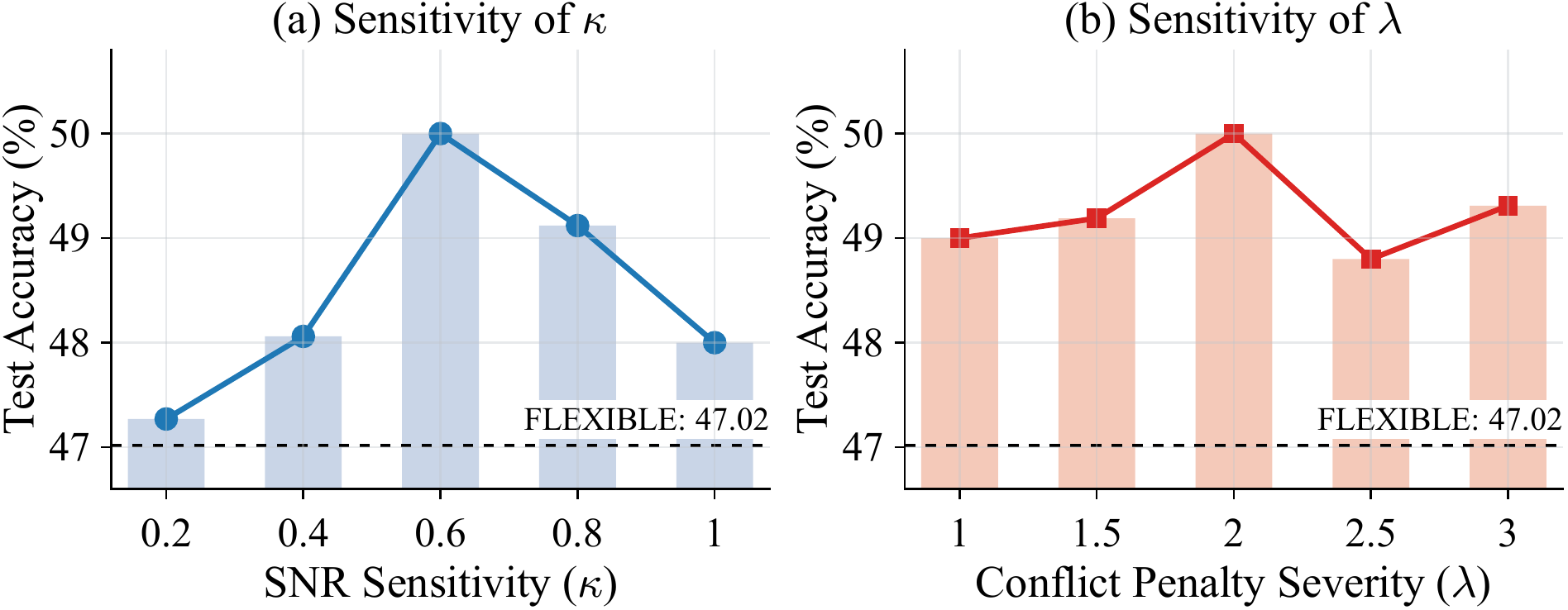}
    \caption{Sensitivity of best test accuracy to $\kappa$ (reliability) and
    $\lambda$ (conflict) on CIFAR-100. The dashed line
    marks FLEXIBLE reference.}
    \label{fig:sensitivity}
\end{figure}

Figure~\ref{fig:sensitivity} sweeps the two coefficients FedIDEALS introduces,
$\kappa$ and $\lambda$, on CIFAR-100.
The best accuracy of $50.00\%$ occurs at $\kappa=0.6$ and $\lambda=2.0$, which
are used in the main configuration, and all tested values stay consistently above the
$47.02\%$ FLEXIBLE reference.
Finally, Table~\ref{tab:ablation} removes one component at a time on
CIFAR-100 at $\alpha=1.0$, along two axes: which branch is scaled (expert or
gating) and which signal drives the scaling (reliability or conflict).
All four variants fall between FLEXIBLE and the complete method.
Scaling the gating branch alone recovers substantially more than the expert branch alone, and the reliability factor alone notably more than the conflict factor alone, which is closest to FLEXIBLE, directly consistent with
\eqref{eq:conflict-factor} leaving aligned updates unchanged and suppressing
only negative-similarity ones.

\begin{table}[!ht]
    \centering
    \caption{Single-run ablation on CIFAR-100 under
    $\mathrm{Dir}(1.0)$.}
    \label{tab:ablation}
    \setlength{\tabcolsep}{7pt}
    \begin{tabular}{lc}
        \toprule
        Configuration & Best accuracy (\%) \\
        \midrule
        Expert branch only & 48.13 \\
        Gating branch only & 49.31 \\
        Conflict factor $c$ only & 47.78 \\
        Reliability factor $\rho$ only & 49.16 \\
        \midrule
        FLEXIBLE & 47.02 \\
        FedIDEALS & \textbf{50.00} \\
        \bottomrule
    \end{tabular}
\end{table}

\section{Conclusion}
\label{sec:conclusion}

In this paper, we propose FedIDEALS to address the residual intra-cluster
heterogeneity left by clustered federated MoE. Unlike uniform step sizes,
FedIDEALS adaptively rescales each parameter layer through a cluster-level
reliability factor and a client-specific conflict factor, with independent
controllers for the expert and gating branches.
Reusing the updates already
produced during training, our framework adds no communication round and no
gating privacy overhead while permitting a tighter bound under the stated conditions.
Experiments on
four benchmarks show consistent accuracy gains and generally lower across-seed
variation than the federated MoE baseline, supporting branch-specific, layer-wise
adaptation for intra-cluster heterogeneity.

\clearpage
\appendix

\section{Proofs of Lemmas 1 and 2}
\label{app:convergence}

Fix a cluster $\Lambda_k$ of $N_k$ clients. Both proofs use the exact
local gradients in \eqref{eq:local-updates}. Let $\mathcal F_t$ denote
the training history before round $t$ and write
$\mathbb E_t[\,\cdot\,]=\mathbb E[\,\cdot\mid\mathcal F_t]$.
The layer scales are computed from the previous round, so the matrices
$\Gamma^{b,t}_{n,k}$ are fixed throughout the local steps of round $t$.
For either branch $b\in\{f,g\}$, the scale bounds give
\begin{equation}
s_{\min}I\preceq\Gamma^{b,t}_{n,k}\preceq s_{\max}I,
\qquad 0<s_{\min}\le s_{\max}<\infty.
\label{eq:appendix-scale-bounds}
\end{equation}
In particular, conditioning on $\mathcal F_t$ leaves the squared scales
outside the expectation in \eqref{eq:block-orth}.

At the end of the local steps, the clean cluster aggregates are
\begin{equation}
\begin{aligned}
\bar w^{t+1}_{k,\mathrm{cl}}
 &=\frac{1}{N_k}\sum_{n\in\Lambda_k}w_n^{t,R_f},\\
\bar v^{t+1}_{k,\mathrm{cl}}
 &=\frac{1}{N_k}\sum_{n\in\Lambda_k}v_n^{t,R_g}.
\end{aligned}
\label{eq:clean-cluster-averages}
\end{equation}
The first aggregate is the next expert iterate. The second is the
gating iterate before the server adds noise.

\subsection{Proof of Lemma~\ref{lem:expert} (Expert Branch)}
\label{app:expert}

\begin{proof}
Following the local-SGD analysis of~\cite{flexible}, define the virtual
iterate $\hat w^{t,r}=N_k^{-1}\sum_{n\in\Lambda_k}w_n^{t,r}$.
Its endpoints are $\hat w^{t,0}=\bar w_k^t$ and
$\hat w^{t,R_f}=\bar w^{t+1}_{k,\mathrm{cl}}=\bar w_k^{t+1}$.
Averaging the local updates in \eqref{eq:local-updates} at step $r$ gives
\begin{equation}
\begin{aligned}
&\hat z^{t,r} = \frac{1}{N_k}\sum_{n\in\Lambda_k}
  \Gamma^{f,t}_{n,k}\nabla f_n(w_n^{t,r}),\\
&\hat w^{t,r+1} = \hat w^{t,r}-\eta_f\hat z^{t,r}.
\end{aligned}
\label{eq:expert-virtual-update}
\end{equation}
Each gradient in $\hat z^{t,r}$ is evaluated at the corresponding
client's local iterate $w_n^{t,r}$.
By $L_f$-smoothness of $\bar f_k$ and the identity
$2\langle a,b\rangle=\lVert a\rVert^2+\lVert b\rVert^2-\lVert a-b\rVert^2$, together with
$\eta_f<1/L_f$,
\begin{align}
E[\bar f_k(\hat w^{t,r+1})]
&\le E[\bar f_k(\hat w^{t,r})]-\frac{\eta_f}{2}E\big[\lVert\nabla\bar f_k(\hat w^{t,r})\rVert^2\big]\notag\\
&\quad+\frac{\eta_f}{2}E\big[\lVert\nabla\bar f_k(\hat w^{t,r})-\hat z^{t,r}\rVert^2\big].
\label{eq:expert-descent}
\end{align}
For the drift term, Jensen's inequality, $L_f$-smoothness, and the scaled client-drift
estimate in \eqref{eq:block-orth} give
\begin{align}
E\big[\lVert\nabla\bar f_k(\hat w^{t,r})-\hat z^{t,r}\rVert^2\big]
&\le\frac{L_f^2}{N_k}\sum_{n\in\Lambda_k}E\big[\lVert\hat w^{t,r}-w^{t,r}_n\rVert^2\big]\notag\\
&\le 9\eta_f^2 R_f^2 L_f^2\,\tilde\sigma^2_{f,k}.
\label{eq:expert-drift}
\end{align}
Substituting \eqref{eq:expert-drift} into \eqref{eq:expert-descent}, applying the PL
condition of Assumption~3 to the cluster objective $\bar f_k$,
$\lVert\nabla\bar f_k\rVert^2\ge2\mu_f(\bar f_k-\bar f^{\star}_k)$, and subtracting
$\bar f^{\star}_k$,
\begin{align}
E[\bar f_k(\hat w^{t,r+1})]-\bar f^{\star}_k
&\le(1-\mu_f\eta_f)\big(E[\bar f_k(\hat w^{t,r})]-\bar f^{\star}_k\big)\notag\\
&\quad+\frac92\eta_f^3R_f^2L_f^2\,\tilde\sigma^2_{f,k}.
\label{eq:expert-step}
\end{align}
Telescoping \eqref{eq:expert-step} over the $R_f$ local steps with
$\sum_{r=0}^{R_f-1}(1-\mu_f\eta_f)^r\le1/(\mu_f\eta_f)$ links the round-$t$ model to the
round-$(t+1)$ clean model, and approximating
$(1-\mu_f\eta_f)^{R_f}\approx1-R_f\mu_f\eta_f$ then unrolling over $t$ rounds (the
geometric sum $\sum_{j=0}^{t-1}(1-R_f\mu_f\eta_f)^j\le1/(R_f\mu_f\eta_f)$) yields
\eqref{eq:expert-bound}.
\end{proof}

\subsection{Proof of Lemma~\ref{lem:gating} (Gating Branch)}
\label{app:gating}

\begin{proof}
After averaging the local gating updates, the server perturbs the clean
aggregate according to
\begin{equation}
\bar v_k^{t+1}=\bar v_{k,\mathrm{cl}}^{t+1}-\eta_g\xi_k^t,
\quad \xi_k^t\sim\mathcal N(0,\sigma^2\kappa_{\mathrm{DP}}^2 I_{d_g}),
\label{eq:gating-server}
\end{equation}
where $\xi^t_k$ is independent of the clean aggregate and the past history.
The clean part is identical to Lemma~\ref{lem:expert} with every $f$-symbol replaced by
its $g$-counterpart, giving
\begin{equation}
\begin{aligned}
E[\bar g_k(\bar v^{t+1}_{k,\mathrm{cl}})]-\bar g^{\star}_k
&\le(1-\mu_g\eta_g)^{R_g}\big(E[\bar g_k(\bar v^t_k)]-\bar g^{\star}_k\big)\\
&\quad+\frac{9\eta_g^2R_g^2L_g^2}{2\mu_g}\,\tilde\sigma^2_{g,k}.
\end{aligned}
\label{eq:gating-clean}
\end{equation}
For the noise injection, $L_g$-smoothness applied to \eqref{eq:gating-server} gives
\begin{equation}
\begin{aligned}
&E[\bar g_k(\bar v^{t+1}_k)]
\le E[\bar g_k(\bar v^{t+1}_{k,\mathrm{cl}})]
+E\big[\langle\nabla\bar g_k(\bar v^{t+1}_{k,\mathrm{cl}}),-\eta_g\xi^t_k\rangle\big]\\
&+\frac{L_g}{2}\eta_g^2E\big[\lVert\xi^t_k\rVert^2\big]
=E[\bar g_k(\bar v^{t+1}_{k,\mathrm{cl}})]
+\frac{L_g\eta_g^2}{2}d_g\sigma^2\kappa_{\mathrm{DP}}^2,
\end{aligned}
\label{eq:gating-noise}
\end{equation}
To see why the linear term vanishes, condition on the clean aggregate.
Its gradient is then fixed, while independence gives
$\mathbb E[\xi_k^t\mid\bar v^{t+1}_{k,\mathrm{cl}}]=0$.
The remaining term depends on the second moment of the Gaussian noise.
Summing the coordinate variances gives
\begin{equation}
\mathbb E\big[\lVert\xi_k^t\rVert^2\big]
=\sum_{j=1}^{d_g}\mathbb E\big[(\xi_{k,j}^t)^2\big]
=d_g\sigma^2\kappa_{\mathrm{DP}}^2.
\label{eq:gating-noise-moment}
\end{equation}
By \eqref{eq:gating-noise}, the expected increase in gating loss
due to a single server perturbation is bounded by
\begin{equation}
\frac{L_g\eta_g^2}{2}\,d_g\sigma^2\kappa_{\mathrm{DP}}^2.
\label{eq:one-round-gating-noise}
\end{equation}
Combining \eqref{eq:gating-clean} and \eqref{eq:gating-noise} and
subtracting $\bar g_k^\star$ gives the recurrence for the gating gap.
With the approximation $(1-\mu_g\eta_g)^{R_g}\approx 1-R_g\mu_g\eta_g$,
the noise contributions over $t$ rounds accumulate with geometric factor
\begin{equation}
\sum_{j=0}^{t-1}(1-R_g\mu_g\eta_g)^j
\le \frac{1}{R_g\mu_g\eta_g}.
\label{eq:gating-geometric-sum}
\end{equation}
Multiplying the one-round contribution by this factor gives the noise
term in \eqref{eq:gating-bound}.
\end{proof}


\begin{thebibliography}{00}
\bibitem{fedavg}
B. McMahan, E. Moore, D. Ramage, S. Hampson, and B. A. y Arcas,
``Communication-efficient learning of deep networks from decentralized data,''
in \emph{Proc. AISTATS}, 2017, pp. 1273--1282.

\bibitem{kairouz}
P. Kairouz \emph{et al.}, ``Advances and open problems in federated learning,'' \emph{Found. Trends Mach. Learn.}, vol. 14, no. 1--2, pp. 1--210, 2021.

\bibitem{fedprox}
T. Li, A. K. Sahu, M. Zaheer, M. Sanjabi, A. Talwalkar, and V. Smith, ``Federated optimization in heterogeneous networks,'' in \emph{Proc. Mach. Learn. Syst. (MLSys)}, 2020, pp. 429--450.

\bibitem{fednoro}
N. Wu, L. Yu, X. Jiang, K.-T. Cheng, and Z. Yan, ``FedNoRo: Towards noise-robust federated learning by addressing class imbalance and label noise heterogeneity,'' in \emph{Proc. Int. Joint Conf. Artif. Intell. (IJCAI)}, 2023.


\bibitem{fedbn}
X. Li, M. Jiang, X. Zhang, M. Kamp, and Q. Dou, ``FedBN: Federated learning
on non-IID features via local batch normalization,'' in \emph{Proc. ICLR},
2021.

\bibitem{scaffold}
S. P. Karimireddy, S. Kale, M. Mohri, S. Reddi, S. Stich, and A. Suresh,
``SCAFFOLD: Stochastic controlled averaging for federated learning,'' in
\emph{Proc. ICML}, 2020, pp. 5132--5143.

\bibitem{feddyn}
D. A. E. Acar, Y. Zhao, R. Matas Navarro, M. Mattina, P. N. Whatmough, and V. Saligrama, ``Federated learning based on dynamic regularization,'' in \emph{Proc. Int. Conf. Learn. Represent. (ICLR)}, 2021.


\bibitem{feddc}
L. Gao, H. Fu, L. Li, Y. Chen, M. Xu, and C.-Z. Xu, ``FedDC: Federated learning with non-IID data via local drift decoupling and correction,'' in \emph{Proc. IEEE/CVF Conf. Comput. Vis. Pattern Recognit. (CVPR)}, 2022.


\bibitem{pfedme}
C. T. Dinh, N. H. Tran, and T. D. Nguyen, ``Personalized federated learning with Moreau envelopes,'' in \emph{Proc. Adv. Neural Inf. Process. Syst. (NeurIPS)}, 2020.

\bibitem{cfl}
F. Sattler, K.-R. M{\"u}ller, and W. Samek, ``Clustered federated learning: Model-agnostic distributed multitask optimization under privacy constraints,'' \emph{IEEE Trans. Neural Netw. Learn. Syst.}, vol. 32, no. 8, pp. 3710--3722, 2021.

\bibitem{ifca}
A. Ghosh, J. Chung, D. Yin, and K. Ramchandran, ``An efficient framework for clustered federated learning,'' in \emph{Proc. Adv. Neural Inf. Process. Syst. (NeurIPS)}, 2020.

\bibitem{fedmix}
M. Reisser, C. Louizos, E. Gavves, and M. Welling, ``Federated mixture of experts,'' arXiv:2107.06724, 2021.

\bibitem{fedem}
O. Marfoq, G. Neglia, A. Bellet, L. Kameni, and R. Vidal, ``Federated
multi-task learning under a mixture of distributions,'' in \emph{Proc. Adv.
Neural Inf. Process. Syst. (NeurIPS)}, 2021, pp. 15434--15447.

\bibitem{flexible}
Z. Li, Z. Chen, Z. Z. Tee, H. H. Yang, and K. F. E. Chong, ``Are mixture of
experts naturally well-suited for tackling data heterogeneity?'' manuscript
submitted to NeurIPS, 2026.


\bibitem{dpsgd}
M. Abadi \emph{et al.}, ``Deep learning with differential privacy,'' in \emph{Proc. ACM SIGSAC Conf. Comput. Commun. Secur. (CCS)}, 2016.



\bibitem{fedadam}
S. Reddi \emph{et al.}, ``Adaptive federated optimization,'' in \emph{Proc. Int. Conf. Learn. Represent. (ICLR)}, 2021.

\bibitem{fedlamb}
B. Karimi, P. Li, and X. Li, ``Fed-LAMB: Layer-wise and dimension-wise locally adaptive federated learning,'' in \emph{Proc. Conf. Uncertainty Artif. Intell. (UAI)}, 2023, pp. 1037--1046.


\bibitem{adam}
D. P. Kingma and J. Ba, ``Adam: A method for stochastic optimization,'' in
\emph{Proc. ICLR}, 2015.

\bibitem{silhouette}
P. J. Rousseeuw, ``Silhouettes: A graphical aid to the
interpretation and validation of cluster analysis,''
\emph{J. Comput. Appl. Math.}, vol. 20, pp. 53--65, 1987.

\bibitem{cifarn}
J. Wei, Z. Zhu, H. Cheng, T. Liu, G. Niu, and Y. Liu, ``Learning with noisy
labels revisited: A study using real-world human annotations,'' in
\emph{Proc. ICLR}, 2022.

\bibitem{survey}
M. Ye, X. Fang, B. Du, P. C. Yuen, and D. Tao, ``Heterogeneous federated
learning: State-of-the-art and research challenges,'' \emph{ACM Comput. Surv.},
vol. 56, no. 3, pp. 1--44, 2023.

\bibitem{dirichlet}
T.-M. H. Hsu, H. Qi, and M. Brown, ``Measuring the effects of non-identical
data distribution for federated visual classification,'' arXiv preprint
arXiv:1909.06335, 2019.


\bibitem{fedspeed}
Y. Sun, L. Shen, T. Huang, L. Ding, and D. Tao, ``FedSpeed: Larger local
interval, less communication round, and higher generalization accuracy,'' in
\emph{Proc. ICLR}, 2023.

\bibitem{fedsmoo}
Y. Sun, L. Shen, S. Chen, L. Ding, and D. Tao, ``Dynamic regularized
sharpness-aware minimization in federated learning: Approaching global
consistency and smooth landscape,'' in \emph{Proc. ICML}, 2023.

\bibitem{fedlesam}
Z. Fan \emph{et al.}, ``Locally estimated global perturbations are better than local perturbations for federated sharpness-aware minimization,'' in \emph{Proc. Int. Conf. Mach. Learn. (ICML)}, 2024.


\end{thebibliography}
\end{document}